# Darwin-27B: A Model with Domain-Specific Post-Training for Scientific Reasoning and Research Workflows

Bo Zhang[1], Bocheng Huang[1], Fei Sun[1], Qianyu Yao[1], Huimei Wang[1,2*]

[1] AIPOCH PTE. LTD., Singapore
[2] Department of Pathology, Zhongshan Hospital, Fudan University, Shanghai 200032, China
* Corresponding author: Huimei Wang

**Abstract**

Darwin-27B is a closed-source, 27B-parameter model adapted from Qwen3.8-27B through continued pretraining (CPT) and supervised fine-tuning (SFT). It targets scientific knowledge, complex reasoning, and problem solving. We propose pairing it with the existing AIPOCH Open-Science workbench for task organization, tool execution, and evidence management. Internal AIPOCH evaluation materials report scores of 97.2%, 81.4%, 63.4%, 51.1%, and 96.0% on GPQA Diamond, SciCode, CritPt v2, HLE-Diamond, and MMMU-Pro, respectively. The same materials report scores of 18.2%, 63.4%, and 41.9% on Terminal-Bench-Science 0.1, AA-AnalystAgent, and VIALS-AA, respectively. The underlying evaluation records are not publicly available.

The source materials list higher scores for Darwin-27B than for Qwen3.8-27B on benchmarks where scores for both are available. Comparisons with the listed frontier models vary by benchmark. We propose organizing execution records into research traces, checking their quality, and screening them for authorization. The resulting candidate materials could support Skills reuse, future model adaptation, or both. Evaluation on held-out tasks would inform subsequent use or deployment. The joint architecture and feedback pathways are design proposals for reusing research experience systematically and supporting continued model improvement.

## 1 Introduction

Scientific research draws on knowledge, methods, and empirical observations. Turning a research question into a reusable research artifact typically involves retrieving evidence, designing analyses, writing code, running tools, interpreting outputs, and verifying results. Evaluation of models for scientific research must therefore examine their answers and reasoning. It must also examine how model outputs lead to results in execution environments and what evidence researchers can inspect.

Existing benchmarks address different aspects of these requirements. GPQA Diamond tests challenging scientific knowledge and reasoning [2]. SciCode assesses scientific problem solving through research coding tasks [3]. CritPt v2 focuses on research-level physics reasoning and computation [4]. HLE-Diamond addresses challenging interdisciplinary questions, and MMMU-Pro assesses multimodal academic understanding [5,6]. Tool-enabled tasks also require file operations, program execution, state management, and artifact verification. Model-level and agent-level evaluations provide complementary information. Reliable completion of the full research process requires evaluation beyond any single benchmark score.

We focus on Darwin-27B and its proposed integration with AIPOCH Open-Science. Darwin-27B is a 27-billion-parameter model post-trained for scientific knowledge, complex reasoning, and problem solving. The workbench organizes tasks and research records, supports tool interactions, and links model recommendations to code, observations, and research artifacts [9,10]. Can research traces that have been reviewed and authorized for use inform improvements to models and workflows?

We address three related questions. First, what scores are reported for Darwin-27B on preliminary scientific benchmarks, and how do they compare numerically with the listed base-model scores? Second, what additional capabilities do tasks with tool execution require, and what do the existing agent scores tell us? Third, how can research records be organized, screened, and evaluated as candidates for subsequent learning? Aggregate model scores and agent task reports inform the first two questions. We address the third through a proposed feedback design.

Darwin-27B uses established CPT and SFT objectives and inherits the base model's native visual architecture. The existing Open-Science workbench provides the setting for execution and evidence management in the proposed collaboration [9,10].

This report makes three contributions. First, we document the disclosed model configuration, its adaptation to scientific tasks through CPT and SFT, and its native visual inference path. Second, we organize internal evaluation materials into a preliminary account of performance by task and state the provenance and limits of these comparisons. Third, we propose model–workbench collaboration and a feedback design covering Skills reuse, future model adaptation, and their combination.

## 2 Model and System Overview

### 2.1 Darwin-27B Model Design and Post-Training

According to unpublished internal AIPOCH model documentation, Darwin-27B has 27 billion parameters. It was developed by post-training Qwen3.8-27B in the scientific domain [1]. The resulting Darwin-27B model is closed-source. The Qwen3.8-27B checkpoint is version 2026.8, revision master, dated August 14, 2026. Darwin-27B carries the revision label master and is dated October 9, 2026. It inherits the base model's parameter count and support for text, images, and video. All eight evaluations use the Darwin-27B master revision with 16-bit bfloat16 (BF16) inference. The model has a native context length of 256K tokens, extendable to one million tokens. The model service version is v1.0.

Darwin-27B is designed for scientific research, with an emphasis on scientific knowledge, complex reasoning, and research problem solving. The knowledge objective covers concepts, specialized literature, and research methods in mathematics, physics, chemistry, biology, and related interdisciplinary fields. The reasoning objective emphasizes multistep logical derivation, quantitative modeling, and integration of scientific evidence. The problem-solving objective covers practical tasks such as scientific programming, numerical computation, data analysis, and task planning. These objectives reflect the steps involved in understanding a problem, reasoning through it, and producing an executable solution. Together, they define Darwin-27B's intended capabilities and guide domain-specific post-training and the selection and organization of scientific evaluation tasks.

Darwin-27B was adapted from Qwen3.8-27B in two post-training stages, continued pretraining (CPT) and supervised fine-tuning (SFT). CPT used causal language modeling (CLM) to minimize next-token prediction loss. The objective was to improve the modeling of specialized scientific knowledge, research literature, and associated language use. SFT applied token-level cross-entropy loss to response tokens to improve instruction following on research tasks. In both stages, updates were limited to approximately 270 million trainable parameters, about 1% of the base model's parameters.

CPT ran for 4,000 steps over one epoch with a global batch size of 256. The peak learning rate was $1 \times 10^{-5}$, and the warmup ratio was 3% (120 steps). SFT ran for 1,500 steps over three epochs with a global batch size of 128. The peak learning rate was $5 \times 10^{-5}$, and the warmup ratio was 5% (75 steps). Both stages used cosine learning-rate decay and a maximum training sequence length of 8,192 tokens. Checkpoint evaluation and model selection used an independent scientific development set of 100,000 samples. The set covers scientific question answering, literature understanding, logical reasoning on scientific tasks, and instruction following. Checkpoints were evaluated every 500 steps to track performance across training stages and guide checkpoint selection.

The CPT and SFT runs are dated October 3 and October 9, 2026, respectively. Their run IDs are Darwin-27B-CPT-001 and Darwin-27B-SFT-001. Both stages used 16 NVIDIA H20 96 GB GPUs and BF16 mixed-precision training. Total training time was 44 hours, corresponding to 704 GPU-hours. The cumulative upper bounds on token processing are approximately 8.389 billion tokens for CPT and 1.573 billion for SFT, totaling approximately 9.96 billion. Each bound is the product of training steps, global batch size, and maximum sequence length. At this upper bound, the simplified 6ND approximation gives a full-parameter-equivalent estimate of approximately $1.61 \times 10^{21}$ FLOPs. N denotes the total parameter count, and D denotes the cumulative upper bound on token processing. This reference estimate assumes full-parameter training. The actual number of effective training tokens and compute consumed under partial parameter updates remain outside the scope of this calculation.

Darwin-27B inherits Qwen3.8-27B's native vision encoder, vision–language feature mapping, and multimodal input processing, allowing it to accept and interpret images directly. The visual components come from Qwen/Qwen3.8-27B. During multimodal evaluation, the preprocessor decodes and resizes raw images and converts them into tensors. The built-in vision encoder extracts features from these tensors. The model maps these features to visual representations compatible with the language model and processes them with the corresponding textual instructions. It combines information across the two modalities to generate evaluation answers.

For MMMU-Pro, evaluation images and textual instructions enter Darwin-27B directly under the applicable configuration. The model's native visual components handle image understanding, cross-modal fusion, and reasoning. For VIALS-AA, the model directly receives scientific images and the corresponding questions for visual information extraction, interpretation, and reasoning. Other evaluations with image inputs use the same native multimodal path for feature extraction, image understanding, and reasoning. Darwin-27B's native components perform all visual understanding in these evaluations. No third-party optical character recognition (OCR) services, external vision models, or external image-understanding tools are used to extract information from images or assist with answers.

The current version combines CPT and SFT in the scientific domain. Future work will explore further SFT optimization, reinforcement learning (RL), and optimization with verifiable feedback. The work will focus on scientific reasoning, complex research problem solving, and the accuracy and reliability of model-generated results.

Darwin-27B retains the parameter count, native multimodal architecture, and long-context capabilities of Qwen3.8-27B. Its combined CPT and SFT target scientific knowledge, complex scientific reasoning, and research problem solving. The post-training protocol specifies optimization objectives, partial parameter updates, and hyperparameters. An independent scientific development set supports periodic checkpoint evaluation and selection. For multimodal tasks, the native vision encoder, vision– language feature mapping, and joint reasoning mechanism support joint understanding and reasoning over scientific images and text. The architecture, post-training configuration, run records, and multimodal inference path provide the technical basis for the eight evaluations reported here. These evaluations cover scientific knowledge, reasoning, analysis, and problem solving in research settings.

## 2.2 Existing Open-Science Infrastructure

AIPOCH Open-Science is an open-source, local-first, model-agnostic AI workbench for scientific research and reproducible workflows [9,10]. As of December 4, 2026, the public release used for reference in this paper is v1.4.1, released on December 2, 2026. The corresponding Git tag is v1.4.1 and the commit is 317d00d9f6458fe2629812b6a40bcf83ba18df22. The workbench supports macOS, Windows, and Linux. Its features include research agents, specialist agents (Specialists), Python/R code execution, scientific data Connectors, reusable research Skills, and research artifact management. It also provides Provenance, an optional Reviewer mechanism, and portable .science research packages. The feature and architecture descriptions are based on the README.md, docs/ROADMAP.md, and official release notes for that version.

AIPOCH Open-Science brings model reasoning, task orchestration, tool invocation, code execution, and record management into one research environment. Configurable service interfaces support multiple models. Reusable Skills organize specialized knowledge, workflows, and conventions for tool use. Scientific data Connectors use built-in resource interfaces and mechanisms such as the Model Context Protocol (MCP) to access external scientific data and specialized tools. The workbench supports Python/R notebooks, shell commands, computing environment management, and access to remote compute resources. Researchers can use these capabilities for scientific programming, numerical computation, data analysis, statistical modeling, and scientific visualization.

AIPOCH Open-Science maintains versions of reports, tables, scientific images, analysis code, notebooks, and other research artifacts. Artifact versions are immutable, and their contents are verified. Provenance records link artifacts and their versions to input data, generated code, execution activities, runtime environments, and review evidence. These links let researchers trace the production of results and the origin of evidence. When they have complete execution instructions, the necessary input data, and a compatible runtime environment, researchers can rerun the workflow associated with an eligible artifact and compare the results. This supports checks of reproducibility for specific research results.

The optional Reviewer mechanism helps identify insufficient evidence, inconsistent reasoning, and mismatches between methods and results. It links its findings to the relevant artifacts and evidence records. Reviewer and Provenance support transparency, inspectability, and traceability through review and process tracing, respectively. Review findings, consistent execution results, and complete records alone are insufficient to independently establish scientific correctness.

Portable .science research packages preserve and exchange selected research records for archiving, review, and collaboration. They can include research conversations and branches, files, artifact versions, notebook execution records, provenance, validation records, runtime configuration, and literature materials. Users can import and replay the records in read-only mode or continue the research in a writable fork. Import and replay do not automatically run historical code, invoke models, or recover the original access credentials. Reproducibility across environments depends on the completeness and compatibility of inputs, executable code, and runtime environments.

AIPOCH Open-Science uses a local-first architecture that stores research project data, user files, artifacts, and run records locally. It governs execution through file access authorization, tool permissions, network access controls, and operation approvals. Calls to remote models, scientific data Connectors, or other external services transmit the relevant task context, query parameters, and compute data. The applicable service interfaces and authorization settings govern those transfers. Actual data flows depend on model deployment, tool configuration, and the execution environment. The workbench is model-agnostic at the interface level. Its scientific reasoning, multimodal understanding, and tool invocation capabilities depend on the model's architecture, training, and service interface.

## 2.3 Scope of Model–Workbench Collaboration

Under the proposed collaboration, Darwin-27B would handle scientific knowledge understanding, complex scientific reasoning, research task analysis, code generation, and action recommendations. AIPOCH Open-Science would manage task context, schedule tools, execute code, relay observations, and record research activities. Task descriptions, user instructions, and relevant materials would provide the context for the model. Darwin-27B would produce analyses, executable code, or recommendations for subsequent actions. The workbench would organize execution through the available tool interfaces and their permission settings. It would return results, errors, and research artifacts as observations for further reasoning, interpretation, and revision. The proposed workflow links model reasoning, tool execution, and feedback in an iterative research process.

The collaboration between Darwin-27B and AIPOCH Open-Science remains a proposal for system architecture and use. Joint deployment and benchmarking under this architecture have yet to be conducted. The eight reported benchmarks cover model and agent task performance under their respective evaluation conditions. They provide no empirical estimate of performance when Darwin-27B and AIPOCH Open-Science run jointly or of gains attributable to workbench orchestration. Evidence of actual use in a future integration would require corresponding run records and research artifacts.

Future joint evaluations will specify the workbench version, model integration settings, tool permissions, and execution environment. The evaluation criteria will include task completion rates, scientific reasoning accuracy, tool execution effectiveness, evidence inspectability, and research artifact quality. Run records, provenance information, and .science research packages will provide the basis for a comprehensive assessment of the practical effectiveness of the proposed architecture.

Figure 1 shows the proposed division of responsibilities and interactions between the model and workbench.

**Figure 1. Darwin-27B and Open-Science: Roles and Proposed Interactions**

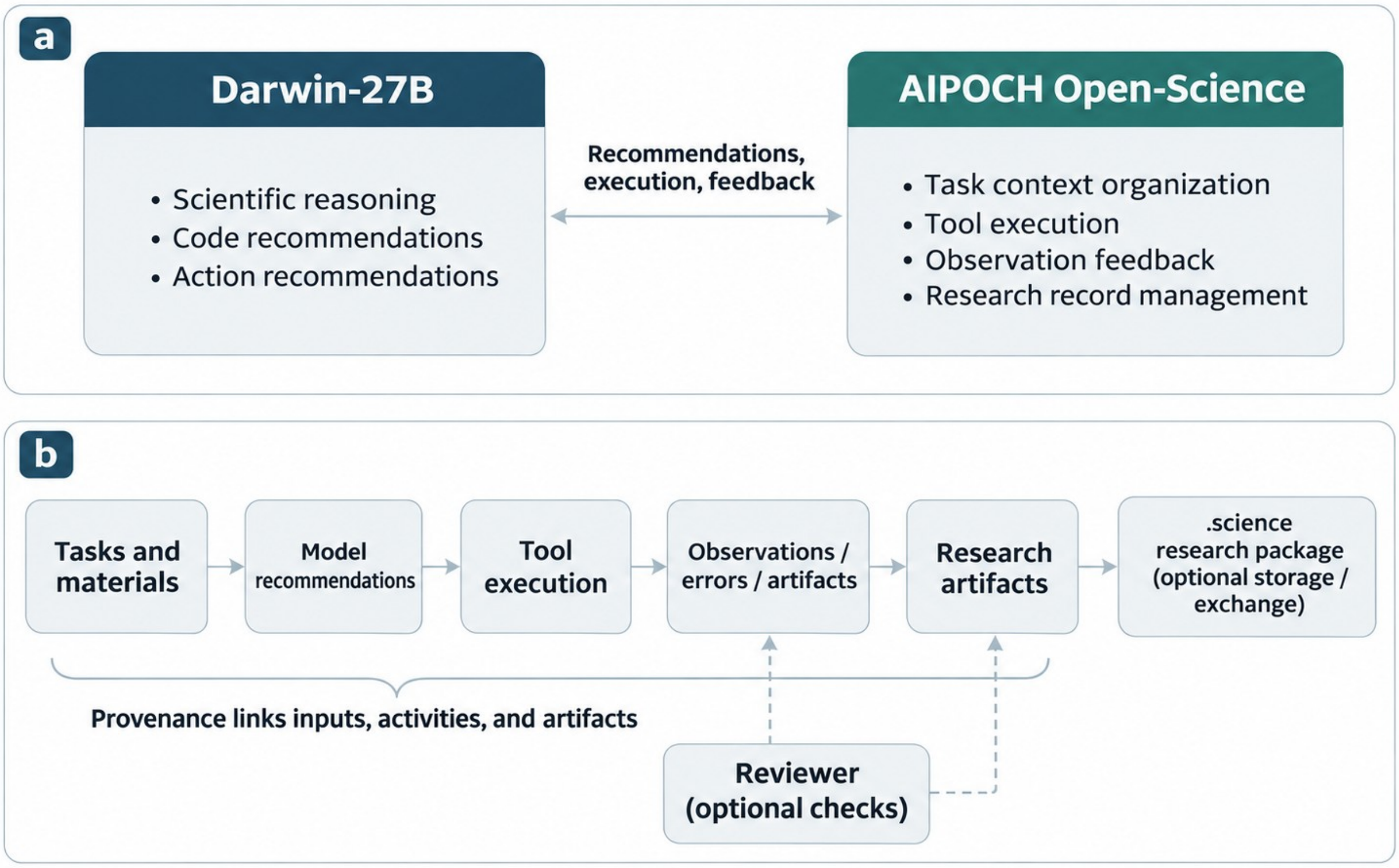

Note: Proposed roles and interactions. Integration and support depend on model, software version, and configuration. Research records and reviews do not certify scientific correctness.

a, Under the proposed design, Darwin-27B provides scientific reasoning, code, and action recommendations. Open-Science organizes task context, tool execution, observations, and research records.

b, Proposed flow of information among tasks, model recommendations, tool outputs, and research artifacts. Provenance links inputs, activities, and artifacts. The optional Reviewer provides auxiliary checks, and .science packages preserve and exchange selected records. Actual integration and the scope of support depend on the model, software version, and configuration. Research records and review findings alone are insufficient to establish scientific correctness or validate gains from joint operation.

# 3 Evaluation Scope and Reporting Methods

## 3.1 Model-Level and Agent-Level Evaluation

We group the eight benchmarks by task emphasis. The model-level group comprises GPQA Diamond, SciCode, CritPt v2, HLE-Diamond, and MMMU-Pro. They assess scientific knowledge and reasoning, scientific code generation, research-level physics problem solving, interdisciplinary knowledge and reasoning, and multimodal understanding, respectively. The agent group comprises Terminal-Bench-Science 0.1, AA-AnalystAgent, and VIALS-AA. They focus on executing scientific tasks in a terminal, quantitatively analyzing data from multiple sources, and interpreting scientific images in an agent harness, respectively. Model-level evaluations can involve tools or agents. For example, the public CritPt v2 implementation uses tools [7]. The interpretation of each result depends on the dataset version, task format, and scoring procedure.

GPQA Diamond (Graduate-Level Google-Proof Q&A Benchmark) assesses graduate- and expert-level scientific knowledge and reasoning. The Diamond subset contains 198 high-quality, four-option multiple-choice questions in physics, chemistry, and biology. The model receives text inputs and chooses from the available options. Scoring compares the model's final choice with the reference answer. The primary metric is accuracy.

SciCode benchmarks scientific programming on real research problems. It covers 16 subfields across physics, mathematics, materials science, biology, and chemistry. The original dataset includes 80 main problems and 338 constituent subproblems, together with scientific background, expert-written reference implementations, and test cases. The model receives a problem description and coding requirements and generates code for the required computation. Scoring checks correctness by running the test cases and comparing computational results. Metrics include pass rates for main problems and subproblems. Evaluation settings vary in whether the model receives scientific background information.

CritPt v2 (Complex Research using Integrated Thinking – Physics Test) assesses research-level physics reasoning. The full version comprises 70 comprehensive research problems and includes a difficult subset of 40 problems. The problems span condensed matter, quantum physics, astrophysics, statistical physics, nuclear physics, high-energy physics, and mathematical physics. They involve complex mathematical derivations, symbolic expressions, numerical computation, and Python function generation. The official scorer verifies submissions and uses problem-solving accuracy as the primary metric. Artificial Analysis's public protocol uses the Stirrup agent harness with offline Python and five independent runs per task [7]. It computes mean accuracy (pass@1) across runs and reports results for the full set and the difficult subset separately.

HLE-Diamond (Humanity's Last Exam Diamond) is a challenging interdisciplinary benchmark revised from the original HLE dataset. It contains 1,000 questions, split equally between knowledge and reasoning. Of those questions, 272 involve images. It covers mathematics, natural sciences, engineering, medicine, humanities, and social sciences. The benchmark uses text-only or combined image–text inputs. Answer matching and semantic equivalence judgments determine whether a generated answer is correct. The primary metric is accuracy.

MMMU-Pro assesses advanced multimodal understanding and reasoning across disciplines. The public dataset provides standard four-option, standard ten-option, and vision-only settings. The standard ten-option version contains 1,730 questions. The additional options reduce the effects of random guessing and textual shortcuts. Tasks involve scientific charts, specialized images, mathematical expressions, and multidisciplinary reasoning, with combined image–text or vision-only inputs. Scoring compares the model's extracted final answer with the reference answer. The primary metric is accuracy.

Terminal-Bench-Science 0.1 assesses agents in realistic scientific workflows executed through a terminal. Version 0.1.0 contains 70 tasks, including 19 in life sciences, 17 in physical sciences, 17 in mathematical sciences, nine in engineering, and eight in earth sciences. Agents perform scientific coding, data processing, numerical computation, and related operations. Task-specific tests verify the results. Artificial Analysis's public protocol uses the mini-swe-agent harness, three independent runs per task, and a limit of 1,000 execution steps. Time limits and compute resources follow the original task configurations. A run succeeds only if it passes all applicable tests. The primary metric is mean task success rate (pass@1).

Artificial Analysis developed AA-AnalystAgent to assess complex quantitative analysis by agents. It comprises 80 tasks across 14 business and scientific domains. The tasks cover multisource data extraction, spreadsheet processing, statistical computation, trend analysis, and quantitative modeling. Inputs include spreadsheets, documents, and analytical questions. Runs use the Stirrup agent harness and a sandboxed Python environment. The public protocol allows up to 100 interaction turns per task and uses five independent runs. Correctness is determined through numerical equivalence checks and model answer matching. The primary metric, $\text{pass}^5$, is the proportion of tasks solved correctly in all five runs. The protocol also reports mean single-run success (pass@1) and success in at least one of five runs (pass@5). The three metrics reflect reliability, average performance, and problem-solving ability under repeated attempts, respectively.

VIALS-AA is Artificial Analysis's adaptation of Handshake AI's Visual Interpretation of Artifacts in the Life Sciences (VIALS) benchmark [7]. It includes 161 tasks and 174 source images across eight categories of scientific visual artifacts. The benchmark assesses interpretation, information extraction, and reasoning over life-science images. The public protocol uses the Stirrup agent harness with offline Python and image-processing tools. It specifies three independent runs per task and allows up to 100 interaction turns. The primary metric, $pass^3$, is the proportion of tasks answered correctly in all three runs. The protocol also reports mean correctness (Average of 3) and the proportion answered correctly at least once (pass@3). The aggregation used for Darwin-27B's reported score cannot be determined from these public definitions. The reference environment includes Tesseract OCR. Darwin-27B uses its native vision encoder and vision–language feature mapping to extract and interpret visual information. It uses no third-party OCR services or external image-understanding models or tools for these operations.

All eight evaluations use the Darwin-27B master revision dated October 9, 2026, with service version v1.0 and BF16 inference. The native context length is 256K tokens and can be extended to one million tokens. Tasks with images use the native multimodal input path. These context lengths describe input-processing capacity. The reasoning budget and maximum output token count for each evaluation cannot be inferred from these lengths.

Reproducing each evaluation requires records beyond the model configuration disclosed above. These records include dataset and task versions, evaluation splits, task IDs, intended and valid task counts, scoring metrics, and scorer versions and commits. They also include system and task prompts, input modalities, tools, network permissions, sampling settings, random seeds, and reasoning and output token budgets. Agent interaction limits, time limits, repetition counts, and run dates are also relevant. Complete prompts, configuration files, task lists, and scoring records are not provided here. Section 3.2 specifies the score sources and scope of comparisons.

Model-level and agent-level evaluations differ in task format, difficulty distribution, scoring, tool conditions, and execution environment. We report each source percentage separately and make no assumption of a common metric across benchmarks. If the metric or aggregation method for a score is unconfirmed, we limit our interpretation to the source report. We do not average percentages across benchmarks or combine them into a unified scientific intelligence score. Differences across benchmarks cannot directly quantify performance loss when applying model capabilities to execution tasks. Each score describes Darwin-27B's performance under the corresponding protocol and task conditions. Taken separately, these scores characterize aspects of scientific knowledge, reasoning, programming, multimodal understanding, and agent execution. The Darwin-27B and AIPOCH Open-Science architecture remains a design proposal. The scores provide no empirical estimate of joint performance or orchestration gains.

### 3.2 Score Sources and Comparison Conditions

We compare Darwin-27B with Qwen3.8-27B, GPT-6 Astra, and Claude Opus 5.5 across scientific knowledge, scientific code generation, complex scientific reasoning, multimodal understanding, and autonomous task execution. The eight benchmarks cover distinct tasks. GPQA Diamond, SciCode, CritPt v2, HLE-Diamond, and MMMU-Pro make up the model-level group. Terminal-Bench-Science 0.1, AA-AnalystAgent, and VIALS-AA make up the agent group. Together, the two groups cover scientific knowledge, specialized reasoning, coding, visual understanding, and practical task execution.

Tables 1 and 2 report scores from internal AIPOCH evaluation materials. The underlying records and complete run configurations are not publicly available. Public release materials [1,11,12] identify the comparison models, Qwen3.8-27B, GPT-6 Astra, and Claude Opus 5.5, and provide technical context. The internal records supply the scores. Qwen3.8-27B has the same 27B parameter count and provides a reference for scientific task performance. GPT-6 Astra and Claude Opus 5.5 serve as high-performing general-purpose references on specialized scientific tasks. An em dash marks a missing score. Missing scores remain distinct from zero and are excluded from the corresponding percentage-point calculations.

We describe performance using reported percentages and percentage-point differences (pp). For each benchmark, we subtract the listed comparator score from the Darwin-27B score.

Scores for large language models and agent systems depend on parameter count, knowledge, reasoning, and post-training strategy. Model versions, sampling parameters, system prompts, and context configurations can also affect scores. Other factors include inference compute budgets, external tool permissions, and execution environments. We draw comparison scores from internal

AIPOCH records. We make no additional assumptions about model snapshots, reasoning effort, sampling settings, or repeated-run conditions that are incompletely disclosed. The differences describe relative performance within the corresponding benchmark. These comparisons do not establish model capability differences under strictly controlled conditions. A similar parameter count alone does not isolate the causal contribution of post-training.

We analyze each of the eight benchmarks separately because they differ in task structure, difficulty, scoring criteria, and execution mechanisms. We do not average unnormalized percentages across benchmarks or replace multidimensional analysis with a composite score. Public benchmark methods and technical documentation [4,7,8] primarily help us check task definitions, procedures, and metrics. The corresponding evaluation records supply the scores. Without complete per-question outputs and repeated-run statistics, we retain the reported scores and percentage-point differences. We do not calculate standard deviations or confidence intervals or test for statistical significance. Within these limits, we describe Darwin-27B's performance on specialized scientific tasks, relative score advantages at comparable parameter counts, and capability limits in comparisons with high-performing general-purpose models.

### 3.3 Agent Harnesses and Metric Interpretation

Three agent benchmarks assess scientific capabilities in interactive environments. Terminal-Bench-Science 0.1 covers scientific tasks executed in a terminal. AA-AnalystAgent covers complex quantitative analysis, and VIALS-AA covers scientific image interpretation and question answering. Tasks may involve multistep planning, tool calls, code execution, environmental feedback, and iterative correction. Requirements and scored outputs vary by benchmark. Some tasks lack separate grades for tool actions or research artifacts. The scores reflect the underlying model's knowledge and reasoning as well as its interactions with the harness, tools, and environment. Agent evaluation therefore measures performance at the system level.

Public benchmark protocols use harnesses such as mini-swe-agent and Stirrup to connect models with execution environments. A harness parses model outputs, schedules tool calls, relays feedback, and manages execution state. Its implementation, prompts, tool protocols, permissions, and resource budgets can affect completion rates. AA-AnalystAgent, VIALS-AA, and Terminal-Bench-Science 0.1 differ in task structure and protocol. We therefore make no assumption that they share a harness, code version, or configuration. We also avoid attributing differences across environments solely to the model. Each score depends on the harness implementation, adaptations, budgets, and repetition mechanism used in its evaluation. The public protocols do not establish those details for the internal runs.

AA-AnalystAgent contains 80 questions across 14 business and scientific domains. It assesses task understanding, information integration, analytical planning, tool use, and result generation. Beyond answering in a single response, the benchmark emphasizes completing multistep analyses and doing so consistently across repeated runs. It defines reliability as completing the same task successfully in all five independent runs. We use pass^k for success in all attempts and pass@k for success in at least one. Accordingly, $\text{pass}^5$ captures consistent success across five independent attempts, while pass@5 captures at least one success across five attempts. The two measures evaluate different properties and have different statistical interpretations. For equally weighted tasks and complete run records, pass^k is the proportion of valid tasks that succeed in all k runs. Combinatorial estimation, task weighting, and other aggregation follow the applicable scoring protocol.

VIALS-AA comprises 161 tasks and 174 source images. It evaluates scientific image interpretation and question answering in an agent harness. Tools can assist visual analysis, and scoring [7] assesses the correctness of the final answer. The protocol assigns no separate grades to planning, tool operations, or research artifacts. In addition to scientific knowledge and visual reasoning, image format, resolution, preprocessing, tool permissions, and harness design may affect performance. The public protocol distinguishes $\text{pass}^3$, pass@3, and mean correctness across runs. These measure success in all three attempts, at least one successful attempt, and average performance, respectively. The actual scoring records identify the metric and aggregation used for a reported score. Task counts and source-image counts are distinct units.

Terminal-Bench-Science 0.1 has a nominal total of 70 tasks. It assesses scientific computation, code execution, and completion of complex scientific tasks in interactive terminals. Scientific coding tasks typically specify inputs and outputs more clearly. Terminal agent tasks involve several operations within an execution environment. Agents interpret requirements, plan, write and run code, manage dependencies, analyze feedback, correct errors, and produce outputs that meet verifier criteria. The benchmark examines whether agents can use specialized knowledge and coding to complete tasks end to end. Scores depend on environment configuration, time, compute resources, file permissions, and verifier rules. With equal task weights and binary success criteria, task success rate is the number of tasks that meet verifier conditions divided by the valid task count. For runs with repetitions, weighting, or other scoring mechanisms, the applicable aggregation method governs the interpretation.

We report agent scores as percentages from the original evaluations. Nominal task totals, valid task counts, and aggregation across repeated runs describe different aspects of the evaluation. AA-AnalystAgent, VIALS-AA, and Terminal-Bench-Science 0.1 differ in task composition and scoring. Their nominal totals alone cannot establish how many tasks succeeded. The reported scores must be interpreted using the corresponding task versions, run counts, and state-reset procedures. Interpretation also depends on timeout and retry rules, verifier criteria, and score aggregation. Without complete task-level scoring records, we cannot assume that all three benchmarks use single runs, binary judgments, or equal task weights. We do not use nominal totals to estimate effective denominators or error ranges.

# 4 Preliminary Results from Evaluation Records

## 4.1 Model-Level Scientific Tasks

Table 1 lists Darwin-27B's reported scores on five model-level benchmarks. Each row gives the source values for one benchmark. Reading across rows shows the range of tasks covered. The scores lack a common scale for ranking capabilities across tasks.

**Table 1. Reported scores on five model-level benchmarks**

| Benchmark | Qwen3.8-27B | GPT-6 Astra | Claude Opus 5.5 | Darwin-27B |
| --- | ---: | ---: | ---: | ---: |
| GPQA Diamond | 89.2 | 96.0 | — | **97.2** |
| SciCode | 46.6 | 56.5 | 66.9 | **81.4** |
| CritPt v2 | 10.6 | 83.1 | 81.7 | **63.4** |
| HLE-Diamond | 15.3 | 63.8 | 67.9 | **51.1** |
| MMMU-Pro | 76.0 | 87.0 | 88.0 | **96.0** |

Note. Scores are percentages from internal AIPOCH materials. The underlying records are not publicly available. An em dash marks an unavailable score. References [1,11,12] document the identities of the comparison models. The available information leaves full alignment of versions, metrics, tools, and budgets unverified. The table contains no scores from a standardized re-evaluation for this paper. The listed values do not establish comparable rankings.

The manuscript does not specify the SciCode problem level or background setting for Darwin-27B's reported score. The MMMU-Pro input variant and the evaluation coverage and aggregation for GPQA Diamond are also unspecified. Public benchmark definitions describe the reference protocols. The score-specific settings and effective denominators for these internal aggregates remain unverified.

In Table 1, Darwin-27B has higher reported scores than Qwen3.8-27B, with the same parameter count, on all five model-level benchmarks. The differences are 8.0, 34.8, 52.8, 35.8, and 20.0 pp on GPQA Diamond, SciCode, CritPt v2, HLE-Diamond, and MMMU-Pro, respectively. These descriptive comparisons span scientific knowledge, coding, complex scientific reasoning, and multimodal tasks.

Darwin-27B has the highest reported score among the available entries for GPQA Diamond, SciCode, and MMMU-Pro. On GPQA Diamond, its score of 97.2% is 1.2 pp higher than GPT-6 Astra's 96.0%. On SciCode, its score of 81.4% is 24.9 pp above GPT-6 Astra (56.5%) and 14.5 pp above Claude Opus 5.5 (66.9%). On MMMU-Pro, its 96.0% score is 9.0 and 8.0 pp above the corresponding values of 87.0% and 88.0%, respectively. These comparisons use the listed source values and remain subject to the limitations for each score described in Table 1.

The reported scores for CritPt v2 and HLE-Diamond are 63.4% and 51.1%, respectively. Both exceed the listed Qwen3.8-27B values and fall below the two frontier-model entries. Section 6 discusses what this pattern across the five model-level benchmarks means within the limits of the available evidence.

## 4.2 Research Agent Tasks

Table 2 lists the reported scores on three agent benchmarks. These results describe additional aspects of performance in tool-enabled environments. The comparisons depend on the harnesses and scoring protocols used in the actual evaluations.

**Table 2. Reported scores on three agent benchmarks**

| Benchmark | Qwen3.8-27B | GPT-6 Astra | Claude Opus 5.5 | Darwin-27B |
| --- | ---: | ---: | ---: | ---: |
| Terminal-Bench-Science 0.1 | 0.5 | 63.3 | 59.0 | **18.2** |
| AA-AnalystAgent | — | 51.2 | 57.5 | **63.4** |
| VIALS-AA | — | 63.0 | 61.0 | **41.9** |

Note. Scores are percentages and share the sources and comparison limits described in Table 1. The corresponding run records are needed to confirm the metric and aggregation for each row. The internal materials also report Qwen3.8-max scores of 45.0% on AA-AnalystAgent and 32.0% on VIALS-AA. This model is distinct from the 27B base model, so the base-model column excludes it. AA-AnalystAgent covers both business and scientific tasks.

The reported Terminal-Bench-Science 0.1 score for Darwin-27B is 18.2%, which is 17.7 pp above Qwen3.8-27B's 0.5%. It is 45.1 and 40.8 pp below GPT-6 Astra (63.3%) and Claude Opus 5.5 (59.0%), respectively.

The reported AA-AnalystAgent score for Darwin-27B is 63.4%, the highest among the available entries. It exceeds GPT-6 Astra (51.2%) by 12.2 pp and Claude Opus 5.5 (57.5%) by 5.9 pp. Its statistical interpretation depends on the actual scoring and aggregation records. The nominal total of 80 alone cannot establish the number of successful tasks. Classifying 63.4% as a strict $\text{pass}^5$ result would require the original scoring and aggregation records.

The reported VIALS-AA score for Darwin-27B is 41.9%. It is 21.1 pp below GPT-6 Astra (63.0%) and 19.1 pp below Claude Opus 5.5 (61.0%). The materials provide no Qwen3.8-27B scores for AA-AnalystAgent or VIALS-AA. They therefore cannot establish a net gain attributable to adaptation from the base model on either benchmark.

## 4.3 Summary of Reported Scores

Darwin-27B has a higher reported score on each of the six benchmarks with available Qwen3.8-27B reference values. It has the highest listed score on GPQA Diamond, SciCode, MMMU-Pro, and AA-AnalystAgent. On CritPt v2, HLE-Diamond, Terminal-Bench-Science 0.1, and VIALS-AA, it falls below both listed frontier-model scores. The relative performance across all eight comparisons depends on the benchmark.

The groups differ in task emphasis, scored outputs, and execution conditions. We keep their raw percentages separate and compute no composite score. Cross-benchmark contrasts cannot quantify capability transfer or identify failure mechanisms. Section 6 discusses the reported results within these limits.

Figure 2 shows Darwin-27B's reported scores for both task levels. Tables 1 and 2 give the comparison model scores.

**Figure 2. Reported Darwin-27B scores**

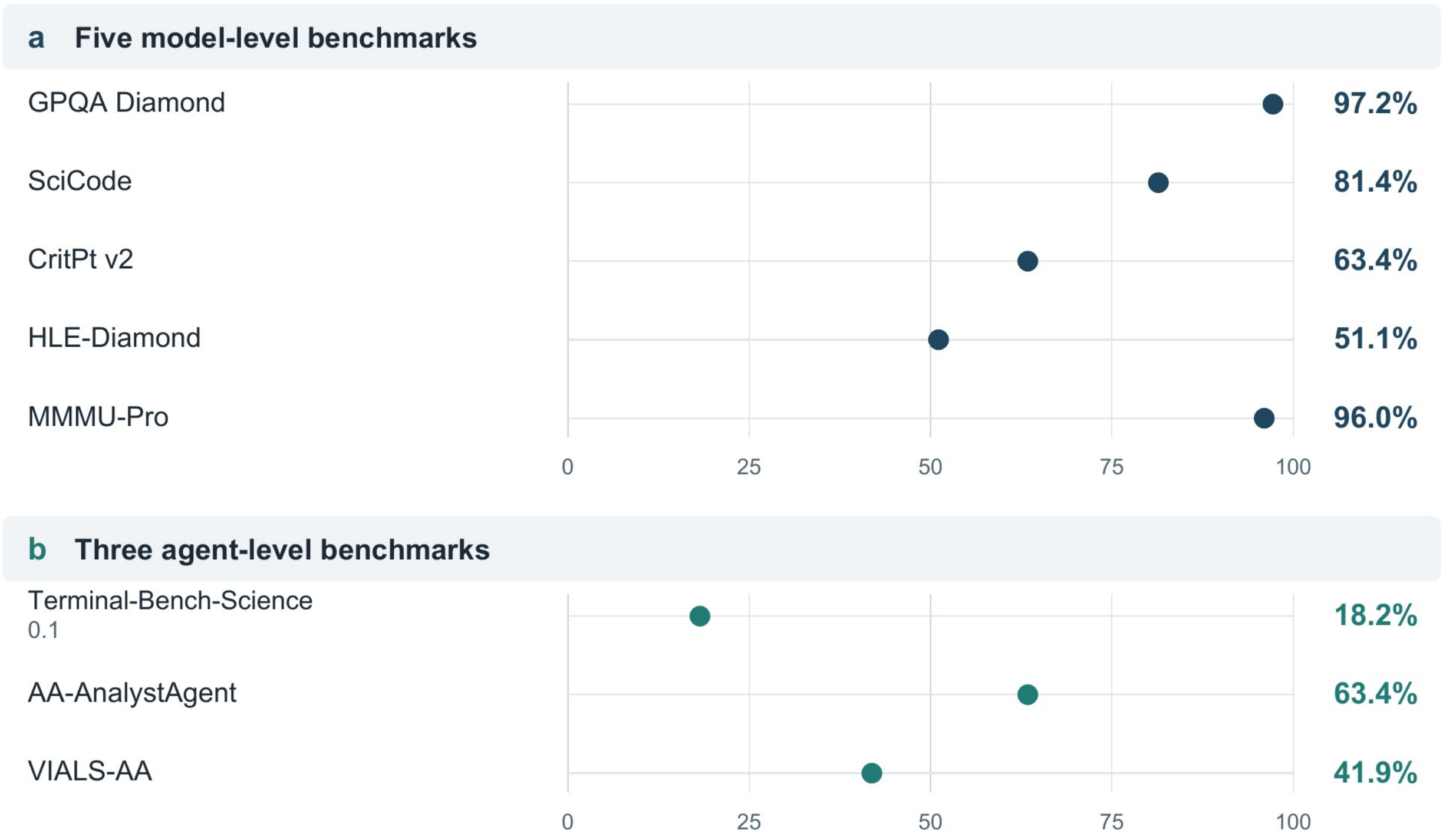

Scores are from internal materials (underlying records not publicly available), not new runs.
Tasks, scoring and execution conditions differ; percentages do not establish cross-task gaps or a unified ranking.
AA-AnalystAgent covers business and scientific domains.

a, Five model-level benchmarks. b, Three agent-level benchmarks. Each point represents a Darwin-27B aggregate score from Table 1 or 2. Labels give the scores as percentages. The figure reproduces scores from existing internal AIPOCH evaluation materials. The underlying records are not publicly available, and the figure reports no new runs performed for this paper. Task design, scoring, and execution conditions differ across benchmarks. The figure provides no estimate of cross-task capability gaps or transfer losses and presents no unified scientific intelligence ranking. AA-AnalystAgent covers business and scientific domains. The figure omits error bars and significance markers that lack support from repeated runs. The corresponding scoring records govern interpretation of metrics, valid task counts, and aggregation across repeated runs. Those records are not fully disclosed here.

# 5 A Proposed Framework for Feedback and Model Iteration Using Traceable Research Records

## 5.1 Generating Candidate Feedback from Execution Records

The workbench organizes tasks, code, observations, and corrections into research records that could support the reuse of research experience. In the proposed process (Figure 3a), task execution produces traces that are organized and screened for quality and authorization. Traces that pass screening become candidate feedback materials. As detailed in Section 5.2 and Figure 3b, these materials could support Skills reuse, future model adaptation, or both. The corresponding held-out evaluation would guide subsequent use or deployment. Skills reuse can proceed independently of specialized post-training.

In the proposed process, researchers would define tasks in the workbench. The model would use context and tools for reasoning, computation, or analysis. To make candidate records traceable, the process would link goals, actions, tool outputs, code, research artifacts, and any necessary corrections. Programmatic checks, evidence review, and domain judgment where needed would distinguish acceptable, failed, disputed, and insufficiently documented traces. These steps would also confirm applicable rights to use the data. Preserved records would require a separate determination of training eligibility.

Screened traces could provide candidate materials for Skills reuse or future model adaptation. Specific training methods and objectives remain questions for further research. In the proposed design, tasks reserved for evaluation would be excluded from model adaptation, Skills construction, and screening-rule tuning. Evaluation on these tasks would guide use or deployment after workflow changes or model updates. This separation is part of the proposed design for future evaluations. The eight reported benchmark results do not verify it. Training activities and any resulting gains require separate records and assessments.

## 5.2 Skills Reuse and Model Adaptation

The proposed framework distinguishes two ways to accumulate research experience. The Skills pathway would draw on reviewed code, procedures, and methods linked to research records. Reuse would require programmatic checks, evidence review, and domain judgment where needed. It would also be subject to applicable authorization, licensing, and confidentiality conditions. Selected materials would be organized into callable Skills, changing the external workflows available to Open-Science. Evaluation would measure task success, execution cost, and recovery from failures after those changes. Evaluation tasks would be held out from Skills construction and screening-rule tuning. This pathway remains a proposal, with no benefits from research-derived Skills reported here.

The model-adaptation pathway would draw on eligible research traces linking goals, actions, tool outputs, code, research artifacts, and corrections. Using these traces would require quality checks, evidence review, and domain judgment where needed. It would also require explicit authorization, lawful licensing, and confidentiality safeguards. Selected traces could support future parameter updates to investigate method selection, reasoning, and recovery from errors. Held-out evaluation would examine task success, execution cost, and recovery from failures after such updates. Evaluation tasks would be kept separate from model adaptation and screening-rule tuning. Specific training methods and objectives remain questions for further research. This pathway remains a proposal. The paper reports no completed model updates driven by research traces or associated gains.

To assess task success, execution cost, and recovery from failures, the proposed evaluation could compare four configurations. These would include no feedback accumulation, Skills only, model updates only, and both Skills and model updates. Training and inference resources would be recorded alongside the outcomes. A temporal split would separate evaluation tasks from the research experience used for adaptation. This design outlines how a future ablation study could distinguish the candidate mechanisms.

## 5.3 Data Use and Validation Boundaries

Under the proposed governance scheme, invoking Darwin-27B would not automatically designate local research records for model training. Collecting, screening, and using candidate training traces would require explicit authorization, lawful licensing, and confidentiality safeguards. These requirements would apply to unpublished findings, personal information, and proprietary data. Where external models or third-party services are involved, the scope of data transfer, processing methods, and limits on use should be specified. The aim is to keep data transfer and use within applicable authorization and security requirements.

The proposed quality controls combine Reviewer feedback, automated screening, and domain expert review where needed. These controls aim to improve the scientific validity, accuracy, and reliability of candidate training traces. Reviewer would flag potential errors, locate gaps in reasoning, and assist human reviewers. Its findings cannot substitute for specialist scientific judgment. Independent scientific validation requires evidence beyond internal quality checks. Later model iterations and evaluations should retain informative failures and negative results. Actual evaluations would be needed to verify model improvements. The aim is to make ongoing improvements to training data governance, quality control, and performance assessment transparent and traceable.

Figure 3 summarizes the candidate feedback pathways and the two ways to accumulate experience. The figure marks model updates and feedback as proposed stages.

**Figure 3. Proposed Research Feedback and Two Accumulation Paths**

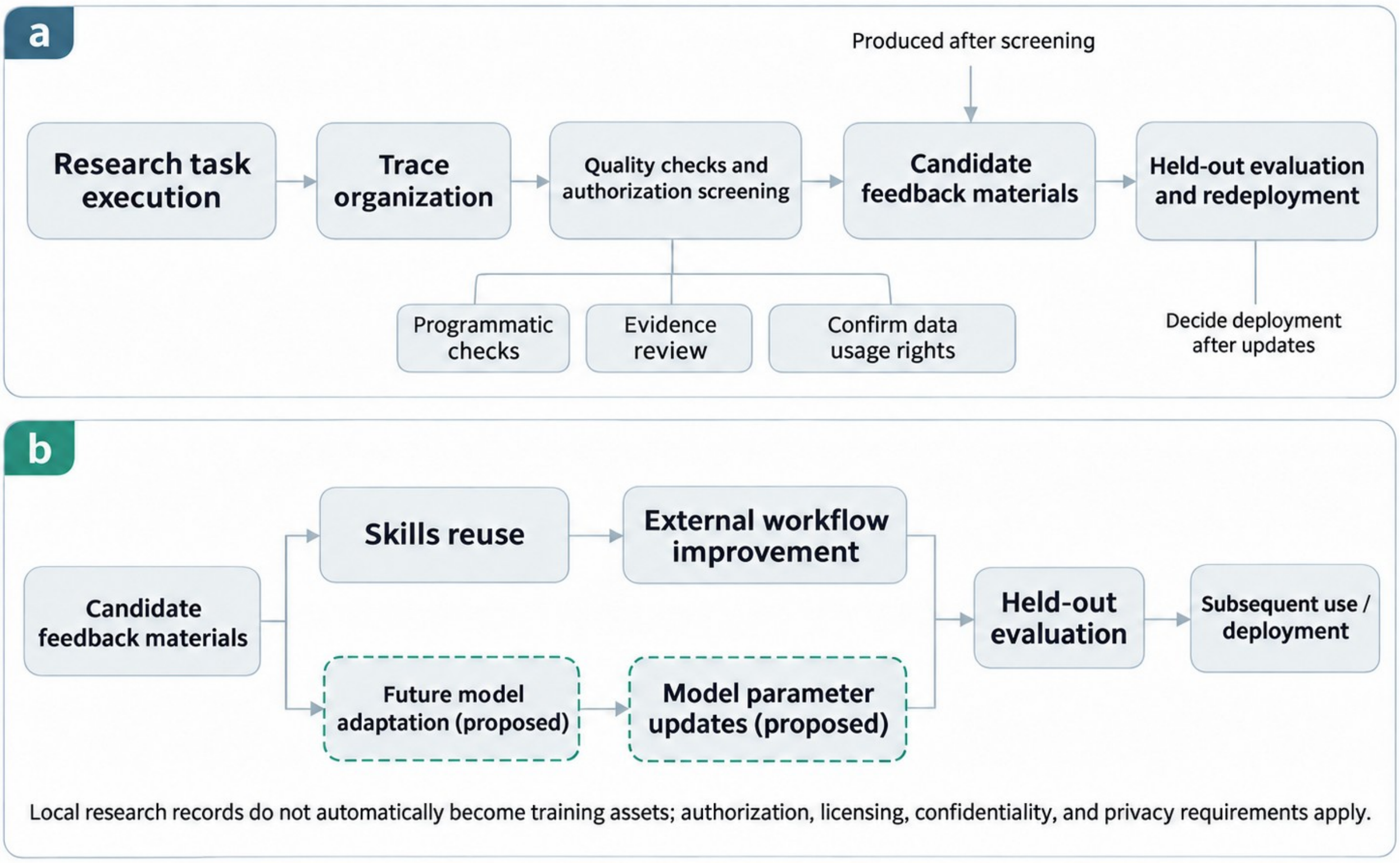

Note: Proposed design awaiting validation. No completed feedback training, Skills gains, or weight-update gains are reported.

a, Research execution records are organized and screened for quality and authorization to generate candidate feedback materials. b, Candidate materials could support Skills reuse or future model adaptation, changing external workflows or model parameters, respectively. Held-out evaluation would determine subsequent use or deployment. Dashed outlines mark the proposed model adaptation and parameter updates. Eligible traces must meet quality, authorization, and licensing requirements. Local research records do not enter training automatically. The design awaits validation. The figure reports no completed feedback training or gains from Skills reuse or weight updates.

# 6 Discussion and Limitations

## 6.1 Interpretation of the Reported Results

Darwin-27B's reported performance varies by task. Its reported scores are higher on all six evaluations with reference scores for Qwen3.8-27B, which has the same parameter count. Among the listed models, it also has the highest reported scores on GPQA Diamond, SciCode, MMMU-Pro, and AA-AnalystAgent. Its reported scores are lower than those of the listed frontier models on the other four benchmarks. Scientific knowledge, code generation, multimodal understanding, and sustained execution place different demands on a model. The observed differences support evaluating specialized models task by task and can help select tasks for follow-up studies. Performance across complete research workflows remains to be established.

CPT and SFT have complementary objectives in the training design. CPT continues language modeling on scientific content. SFT focuses on organizing and applying relevant knowledge when following research instructions. Scientific code can express specialized reasoning in a form that can be executed and inspected, linking problem understanding to concrete computational procedures. Darwin-27B's reported results on SciCode and MMMU-Pro illustrate its coverage of code generation and image-text understanding, respectively. These observations provide a preliminary account of Darwin-27B across tasks and motivate further evaluation of scientific-domain adaptation. The current comparisons cannot establish the net effect of adaptation or isolate the contributions of CPT, SFT, or particular data categories. Establishing an advantage in cost or resource efficiency also requires evidence beyond parameter count.

Differences between model-level and agent-level results support assessing research execution as a separate capability. On SciCode and AA-AnalystAgent, the reported Darwin-27B values exceed the listed frontier-model scores. On Terminal-Bench-Science 0.1, its reported score is lower than both frontier-model reference values. The comparisons therefore vary even across agent tasks. These patterns motivate further study of task planning, tool interaction, environmental adaptation, and feedback handling. Differences in tasks and metrics prevent these comparisons from quantifying capability transfer losses. Identifying specific bottlenecks also requires execution traces.

MMMU-Pro and VIALS-AA differ in what they score. MMMU-Pro covers broad multimodal academic questions. VIALS-AA scores answers to questions about specialized scientific visual artifacts in an agent evaluation harness. The benchmarks also differ in content, task structure, tool conditions, and scoring procedures. Darwin-27B's relative positions motivate further study of domain-specific visual reasoning and analysis with tools. Identifying any bottlenecks in autonomous visual action requires evidence beyond these relative positions.

The proposed division of responsibilities between Darwin-27B and Open-Science offers a system-level perspective on these differences. The model would handle reasoning and recommend actions. The workbench would organize context, execution activities, and records of research artifacts. The design is intended to let researchers inspect answers, code, tool outputs, and the provenance of results together. It could help assess both task completion and how readily the process can be inspected. The eight reported scores come from their respective evaluation environments. Assessing the joint system's practical contribution requires corresponding execution records and examination of its research artifacts.

The research feedback framework distinguishes two ways to accumulate experience. Skills reuse retains reviewed methods and procedures in external workflows. Future model adaptation may change how the model selects methods and reasons. Evaluating these paths separately can help determine whether improvements arise from task organization, tool use, or parameter updates. Research records support process inspection and could also serve as materials for reuse and learning. Later use would remain subject to quality checks and screening for authorization and licensing. Any benefits must be assessed through held-out evaluation.

## 6.2 Main Limitations

This paper specifies model versions, the main settings for the two stages of post-training, and the native visual input path. Verification of the training data composition, its overlap with evaluation data, and some run details remains limited. The records underlying the internal model and evaluation materials are not publicly available. This limits independent reproduction of the reported scores, checks for contamination, and attribution of effects to specific training mechanisms. The available disclosures do not establish fully matched conditions across comparison models. Complete per-question outputs and statistics from repeated runs are unavailable here. The percentage-point differences therefore serve a descriptive purpose. We do not use them to assess statistical significance or to rigorously estimate the net effect of post-training.

This paper reports no controlled study of the effects of deploying Darwin-27B and Open-Science together or experiments on model updates driven by research traces. Claims about reliability in open-ended research, the scientific correctness of research artifacts, or long-term benefits require evidence beyond benchmark scores. The current evaluations support comparisons within the tasks covered. The proposed collaboration architecture and feedback framework provide a basis for further study. These three elements should be interpreted in light of the evidence available for each.

## 6.3 Directions for Further Validation

The current performance profile points to several questions for further evaluation. For scientific programming and multimodal understanding, future studies could test the stability and applicability of the reported advantages. For terminal and visual agent tasks, execution traces could help examine planning, tool protocols, environmental states, and feedback handling. Matched comparisons with the base model and analyses of individual training stages could help distinguish the effects of adaptation from those of run configurations. Investigating failures requires evidence beyond cross-benchmark percentages.

Future model comparisons should keep the evaluation harness, tools, and budget fixed. Run records should distinguish scientific errors, coding errors, tool protocol issues, environmental failures, and budget exhaustion. An evaluation of Darwin-27B with Open-Science should link conclusions and research artifacts to the joint runs that produced them. Such records would allow separate examination of model performance, execution conditions, and workbench responsibilities.

A joint evaluation could hold the model, workbench, tools, and resources fixed while examining task completion, process inspectability, research artifact quality, and execution cost. To evaluate feedback, investigators could define candidate traces and screening rules, then assess Skills reuse, model updates, and their combination on held-out tasks. Recording failures, negative results, and cases where the approach is inapplicable can help identify experiences worth reusing and test whether any benefits extend beyond the original tasks. These evaluations would clarify the contribution of each component and test whether joint operation or feedback training improves performance.

## 7 Conclusion

We document Darwin-27B's scientific-domain adaptation through CPT and SFT and provide a preliminary account of its reported performance by task. The tasks cover scientific knowledge, specialized scientific reasoning, scientific code generation, multimodal understanding, and agent execution. We also propose collaboration with Open-Science and feedback pathways for Skills reuse, future model adaptation, or both. On all six benchmarks with available entries for the 27B-parameter Qwen3.8-27B reference model, the source materials list higher scores for Darwin-27B. They also list higher scores for Darwin-27B than for the available frontier-model entries on GPQA Diamond, SciCode, MMMU-Pro, and AA-AnalystAgent. These descriptive differences are subject to the disclosed configuration and scoring limits. They motivate evaluations of Darwin-27B under matched conditions on selected research tasks.

The reported performance varies by task. Problem understanding, code generation, and image interpretation are relevant to sustained execution in tool-enabled environments. These capabilities and sustained execution should be evaluated separately. Scientific code can turn reasoning into executable analysis. Completing research tasks also requires managing dependencies, responding to execution feedback, and verifying results. Distinguishing these stages helps identify where model adaptation and workbench design can provide support. Together, model-level and agent-level results can inform model selection and system design for the target tasks, execution environments, and artifact inspection. A high score on a single benchmark cannot substitute for evaluation of a complete task. The current comparisons also cannot isolate the causal contributions of individual training factors or the joint system.

The proposed collaboration connects specialized reasoning, research execution, and experience accumulation in a framework for further testing. The Skills pathway would reuse methods and workflows at the workbench level. Future model adaptation would aim to change model behavior. Both pathways could use research traces that pass quality checks and authorization screening. The sources and applicability of any benefits require separate study through corresponding runs and evaluation on held-out tasks. The task-level performance profile and the proposed designs provide a basis for assessing how the model, workbench, and research feedback each contribute to research processes that can be inspected.

## AI Assistance Disclosure

The authors used Codex (OpenAI) to edit the English text and help draft parts of the Discussion and Conclusion based on the reported results. The authors take full responsibility for the final manuscript.

## Data and Code Availability

Darwin-27B is a closed-source model following post-training. Its weights are not publicly released. This preprint does not provide the training data, training and evaluation code, complete run configurations, task-level outputs, or internal evaluation records.

The public AIPOCH Open-Science paper and workbench release document the workbench architecture and supported workflows [9,10]. These resources do not provide Darwin-27B model weights or internal training and evaluation materials. An overview of the workbench is available on the AIPOCH website.